\documentclass[conference]{IEEEtran}
\IEEEoverridecommandlockouts
\usepackage{times}

\usepackage[numbers]{natbib}
\usepackage{multicol}
\usepackage[bookmarks=true,hidelinks]{hyperref}

\usepackage{graphicx}
\usepackage{amsmath,amssymb}
\usepackage{booktabs}
\usepackage{array}   %
\usepackage{multirow}
\usepackage[table]{xcolor}
\usepackage{xspace}
\usepackage{capt-of}  %
\graphicspath{{figures/arxiv/}{figures/}}

\newcommand{\method}{HanToken\xspace}
\newcommand{\benchdex}{Bench2Dex\xspace}
\newcommand{\dexjoco}{DexJoCo\xspace}
\newcommand{\dexjocox}{DexJoCo-X\xspace}

\newcommand{\embed}{\phi}      %
\newcommand{\readout}{\psi}    %

\newcommand{\tabletitle}[1]{%
  \refstepcounter{table}%
  \par\begingroup\noindent\small\raggedright
  \textbf{TABLE~\Roman{table}:}~#1\par\endgroup\vspace{0.6mm}}%

\begin{document}

\newcommand{\hantokentitle}{HanToken: Compact Visuomotor Policies for Bimanual Dexterous Imitation}
\title{\hantokentitle}
\hypersetup{
  pdftitle={\hantokentitle},
  pdfauthor={Yanan Zhou, Zhaoyan Qian, Zihao Li, and Weiming Zhi}
}
\author{Yanan Zhou, Zhaoyan Qian, Zihao Li, and Weiming Zhi
  \thanks{School of Computer Science, The University of Sydney, Australia.}%
  \thanks{\texttt{Weiming.Zhi@sydney.edu.au}.}}

\newsavebox{\hantokenteaser}
\begin{lrbox}{\hantokenteaser}
  \begin{minipage}{\textwidth}
    \centering
    \includegraphics[width=.95\linewidth]{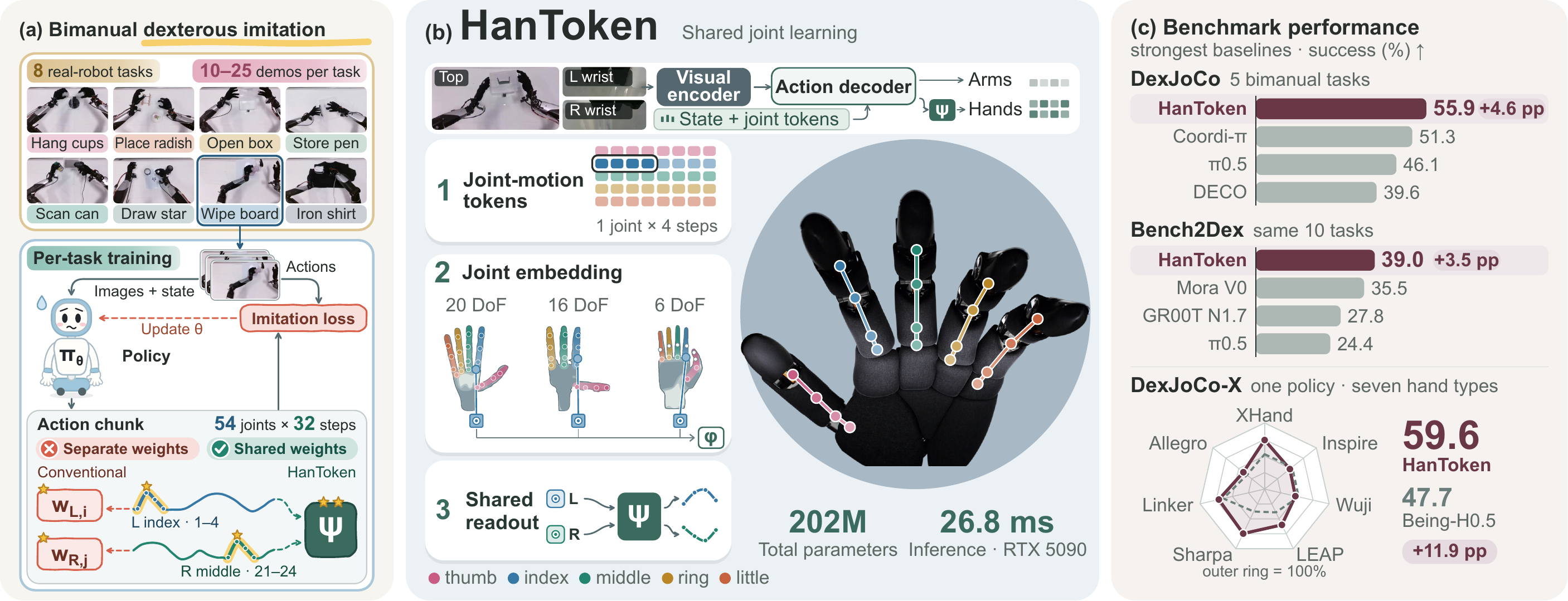}
\captionof{figure}{\textbf{Shared supervision for bimanual imitation.} (a) Dashed arrows trace joint targets to separate output weights $w_{L,i}$ and $w_{R,j}$ or to the shared readout $\readout$. (b) Hands with different degrees of freedom use the same joint embedding $\embed$. (c) Closed-loop gains are in percentage points (pp).}
    \label{fig:teaser}
  \end{minipage}
\end{lrbox}
\IEEEaftertitletext{%
  \vspace{-1.2\baselineskip}%
  \noindent\usebox{\hantokenteaser}\endgraf %
  \vspace{4pt}}

\maketitle

\begin{abstract}
In bimanual dexterous imitation, a policy must coordinate dozens of arm and hand joints from limited demonstrations. Pretraining offers additional experience from large real or simulated datasets. We hypothesize that joint motions recurring across fingers, hands, and time can provide shared supervision.
We introduce \method, a compact visuomotor policy that jointly predicts arm and hand actions. After mirror alignment, one readout predicts target angles for each hand joint over short time blocks. Finger identity and kinematic depth align joints across designs.
With its action decoder trained from scratch, \method exceeds the mean success reported for pretrained policies on \dexjoco and \benchdex. With demonstrations held fixed, short joint trajectories and cross-hand sharing each improve task success on \dexjoco, while encoding joint correspondence helps a single policy control different hand designs on \dexjocox. On a real robot, \method outperforms the baselines on every task, with the largest gains on bimanual tool use.

Project web is \href{https://aus.bot/research/hantoken/}{https://aus.bot/research/hantoken/}.
\end{abstract}

\IEEEpeerreviewmaketitle

\newcommand{\HanTokenArXiv}{}
\section{Introduction}
\label{sec:intro}

In bimanual dexterous imitation, a policy must coordinate dozens of arm and hand joints as hand--object contacts form and shift.
A teleoperated demonstration gives joint targets at every step along one sequence of contacts~\citep{shaw2025bidex}.
A few such trajectories cover only a narrow range of coordinated motions.
Pretraining can broaden this experience. GR00T~N1 combines robot demonstrations, human videos, and synthetic data during training~\citep{nvidia2025gr00t}. In SPD, pretraining on simulated teleoperation improves real-robot performance after fine-tuning~\citep{kamat2026spd}.
In the same task data, different bimanual actions can contain similar short finger motions.
\ifdefined\HanTokenArXiv\else We aim to use this action supervision more fully to train a compact visuomotor policy to control both arms and hands in concert.\fi

A common approach predicts one vector of arm and hand commands per future step~\citep{zhao2023act}.
Figure~\ref{fig:teaser}(a) shows the separate output weights assigned to each joint.
Each target directly trains only the output weights for its joint.
If a motion occurs mainly on one hand, the corresponding output on the other sees few examples of it.
Coordi-$\pi$ shares a projection across hands, so targets from matching joints train the same output~\citep{meng2026coordipi}.
ACiT uses the same linear projection for every joint, with a separate output for each step of the predicted trajectory~\citep{wu2026acit}.
Even a frequently demonstrated motion can yield few examples per output if it recurs at different joints or time offsets.
We propose predicting short single-joint trajectories. A compact policy can then pool these examples across hands and time blocks while predicting the full bimanual action.

\ifdefined\HanTokenArXiv
In Figure~\ref{fig:teaser}(b), each \method hand token represents four consecutive position targets for one joint.
\else
We introduce \method, the compact visuomotor policy shown in Figure~\ref{fig:teaser}(b). Each hand token represents four consecutive position targets for one joint.
\fi
We align joint order and rotation directions across the two hands before applying a common joint embedding. Each token retains its hand and finger identity.
Given camera images and robot state, a single decoder predicts the actions of both arms and hands together.
At the output layer, four-step trajectories from different joints and time blocks on either hand all train the same weights.

The 202M-parameter \method policy for \dexjoco pairs a frozen visual encoder with an action decoder trained from scratch on task demonstrations.
On the \dexjoco and \benchdex tasks in Figure~\ref{fig:teaser}(c), \method exceeds the mean closed-loop success rates reported for the pretrained vision--language--action models $\pi_{0.5}$ and GR00T.
With the same demonstrations on four \dexjoco tasks, switching from per-step action vectors to short joint trajectories improves closed-loop success. Sharing the hand mappings improves it further.
On \dexjocox, one policy trained across seven hand designs achieves the highest mean success among the methods compared.
We evaluate task-specific policies on eight real-robot tasks using two arms with five-fingered hands. During one deployment run, median inference time was \ifdefined\HanTokenArXiv 26.8\else 25.6\fi\,ms on an RTX~5090.
We will release our code and demonstrations.

\noindent Our contributions are as follows.
\begin{itemize}
  \item We hypothesize that predicting short trajectories for individual joints helps a compact policy make better use of limited demonstrations by learning from motions that recur across fingers, hands, and time.
  \item We introduce \method, a compact visuomotor policy that jointly predicts arm and hand actions. One output layer predicts short trajectories for each hand joint and pools supervision across fingers, hands, and time blocks.
  \item We test our policy for bimanual dexterous imitation on eight real-robot tasks with few demonstrations per task. In simulation, we surpass baselines on three benchmarks and control seven hand designs with one policy.
\end{itemize}

\section{Related Work}
\label{sec:related}

\textbf{Bimanual dexterous imitation.}
$\pi_{0.5}$ and GR00T train on diverse robot data~\citep{black2025pi05,nvidia2025gr00t}, while SPD pretrains on simulated teleoperation~\citep{kamat2026spd}.
DexUMI collects human demonstrations for different robot hands~\citep{xu2025dexumi}, while DexMimicGen synthesizes bimanual trajectories from a few demonstrations~\citep{jiang2025dexmimicgen}. In \mbox{NestDex}, the operator guides the arm while a learned hand skill controls the fingers~\citep{zhao2026nestdex}.
Human fingers move together in daily activities~\citep{ingram2008hand}, and coordination patterns can persist when the hands exchange roles~\citep{shenoy2026synergies}. We ask whether a compact policy can learn from joint motions that recur across fingers and hands in a small set of robot demonstrations.

\textbf{Action representations for imitation.}
VQ-BeT quantizes action chunks~\citep{lee2024vqbet}, FAST encodes them in the frequency domain~\citep{pertsch2025fast}, and OAT learns ordered codes for autoregressive prediction~\citep{liu2026oat}.
Other policies encode kinematic neighborhoods~\citep{patel2025getzero,sferrazza2024bot}, per-joint temporal context~\citep{suzuki2026morphology}, or quantized hand configurations~\citep{feng2026dqrise}.
SAT~\citep{lei2026sat} and ACiT~\citep{wu2026acit} represent each joint's full trajectory with one token. ACiT shares its readout across joints, with a separate output for each future step.
In \method, targets at the same offset in successive four-step blocks train the same weights.

\textbf{Sharing supervision across hands.}
Bimanual policies exploit left--right symmetry in reinforcement learning~\citep{li2025symdex} and gripper imitation~\citep{zhang2026equibim}.
BiRoAD separates shared coordination from arm-specific roles~\citep{shen2026biroad}, while BiCAT learns a common motion representation for both arms~\citep{liu2026bicat}.
Coordi-$\pi$ shares an output projection across hands, pooling targets from corresponding joints~\citep{meng2026coordipi}.
Across hand designs, UniDex aligns actuators by function~\citep{zhang2026unidex}, while XL-VLA decodes shared latent actions into hand-specific commands~\citep{jiang2026xlvla}. In \method, short trajectories from the left index and right middle fingers train the same joint readout across time blocks.

\section{Action Supervision in Bimanual~Dexterous~Imitation}
\label{sec:problem}

Let $A^\star$ denote the expert command matrix, with one row per control step and one column per arm or hand coordinate. For hand joint $j$, the commands over $L$ consecutive steps starting at $k$ form a short joint trajectory,
\begin{equation}
\mathbf y^\star_{j,k}=(A^\star_{k,j},\ldots,A^\star_{k+L-1,j}).
\label{eq:joint-target}
\end{equation}
Across demonstrations, similar trajectories can recur on different fingers, on either hand, and at different times.

\textbf{Hypothesis.} Predicting short trajectories for individual joints should help a compact policy make better use of limited demonstrations by learning from motions that recur across~fingers, hands, and time.

\section{HanToken}
\label{sec:method}

Given the current images and robot state, \method predicts $H$ steps of synchronized arm and hand commands with one decoder. Each hand query predicts a \emph{joint trajectory} of $L$ consecutive position commands starting at its time block. A hand with $J$ actuated joints contributes $J(H/L)$ queries spanning nonoverlapping blocks from the current step.

\begin{figure*}[t]
  \centering
  \includegraphics[width=\textwidth]{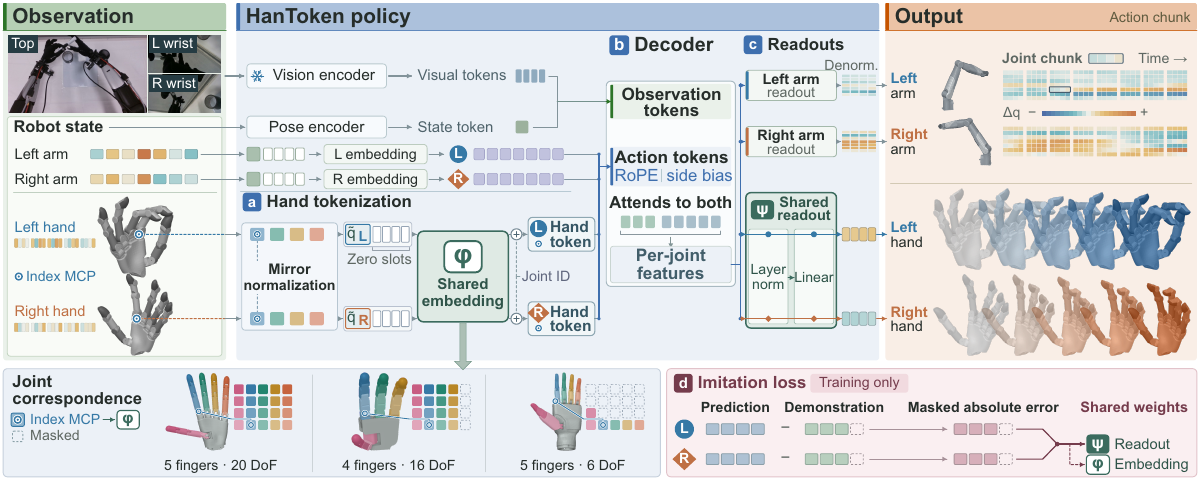}
  \caption{\textbf{HanToken policy.} (a) $\embed$ embeds normalized left and right joint angles $\tilde q_L$ and $\tilde q_R$. (b) Queries use rotary position embeddings (RoPE). (c) $\readout$ predicts four hand-joint positions per query. Colors show commanded angles relative to the initial measured angles ($\Delta q$). (d) Both hands train the shared $\embed$ and $\readout$.}
  \label{fig:overview}
\end{figure*}

In Figure~\ref{fig:overview}, a frozen visual encoder maps overhead and wrist images to patch tokens tagged by camera and image position. \emph{Cross-hand sharing} ties the joint embedding, hand state projection, and joint readout across sides. The state encoder sums the projected hand states and separate arm projections. This state token conditions all queries, while each joint's measured position initializes its own queries.

\subsection{Shared Embedding for Hand Joints}
\label{sec:joint-tokens}
\label{sec:mirror}

Figure~\ref{fig:overview}(a) follows the left and right index metacarpophalangeal (MCP) joints through the shared embedding. Corresponding joints may occupy different command slots or use opposite axis directions. After matching joints, we apply the sign $d_j$ to each measured or commanded angle $v_j$. We estimate the mean $\mu_j$ and scale $\sigma_j$ from the aligned training commands and use them to normalize the angle,
\begin{equation}
\tilde v_j=\frac{d_j v_j-\mu_j}{\sigma_j},
\qquad d_j\in\{-1,+1\}.
\label{eq:hand-coordinates}
\end{equation}
Spreading a finger outward can increase its measured angle on one hand and decrease it on the other. After aligning measurements and commands, we pool training targets from both active hands to normalize corresponding joints.

We encode the normalized measured angle $\tilde q_j$ with a function $\embed$ shared by all hand joints. The embedding $\mathbf e_j$ identifies the hand and finger in the initial query
\begin{equation}
\mathbf x_j=\embed(\tilde q_j)+\mathbf e_j .
\label{eq:local-query}
\end{equation}
All blocks start from the joint's current measured angle, with the command slots set to zero in training and inference. Demonstrated future commands enter only through the loss.

\phantomsection
\label{sec:crosshand}
Across hand designs, a joint's finger and kinematic depth identify its role. The correspondence inset highlights the index MCP joint on hands with 20, 16, and 6 degrees of freedom. All three use $\embed$ for this joint. Dashed cells mark unused slots. We mask these slots and inactive hands in attention and in the loss. Passive joints have no independent targets. In multi-hand training, the state token encodes hand design and task.

\ifdefined\HanTokenArXiv
For the 32-step horizon in Figure~\ref{fig:overview}, the highlighted index MCP joint contributes eight queries on each hand design. A hand with 20 actuated joints contributes 160 valid queries in total, while a hand with six contributes 48. The four readout positions still denote the same four time offsets for the index MCP on either design.
\fi

\subsection{Shared Readout for Joint Trajectories}
\label{sec:structure}

One hand may hold an object steady while the other adjusts its grasp. In the decoder shown in Figure~\ref{fig:overview}(b), each hand query attends to the observation tokens and to action queries for both arms and hands. Cross-block attention lets the decoder predict an early finger adjustment and a later wrist motion together.

\emph{Hand-position encoding} combines joint identity $\mathbf e_j$, rotary position encodings~\citep{su2024roformer} for finger chain and joint depth, and a learned same-side or opposite-side bias in each attention head. A further rotary coordinate indexes time blocks. A single softmax over valid action and observation tokens lets each query draw on the scene and both hands.

Let $\mathbf z_{j,k}$ be the resulting feature for joint $j$ and the block starting at step $k$. The shared readout $\readout$ in Figure~\ref{fig:overview}(c) maps it to $L$ position commands,
\begin{equation}
\hat{\mathbf y}_{j,k}=\readout(\mathbf z_{j,k})\in\mathbb R^L .
\label{eq:shared-readout}
\end{equation}
Every hand query uses the same layer normalization and linear projection. The two hands can receive different position targets because they supply different features to $\readout$.

Each arm has its own embedding and readout, with one query per arm joint under joint control or one per wrist under pose control. We place the command at offset $r$ for coordinate $c$ in row $k+r$ of the synchronized command matrix $\hat A$,
\begin{equation}
\hat A_{k+r,c}=[\hat{\mathbf y}_{c,k}]_r,\qquad r=0,\ldots,L-1 .
\label{eq:synchronized-command}
\end{equation}
In the output panel, each heatmap row follows one joint over time. The outlined cells span one block, colored by the commanded angle relative to the initial measurement. The blue and orange poses illustrate successive left- and right-hand commands on the same time axis.

\subsection{Imitation Training and Execution}
\label{sec:training}

Figure~\ref{fig:overview}(d) compares each prediction with the expert command for the same hand, joint, and time step. Consider a left index finger trajectory and a later right middle finger trajectory. Their first commands train the same output weights in $\readout$, as do the commands at each subsequent offset. Both errors update $\embed$ through the respective queries.

For sample $n$, let $\mathcal C_n$ denote its active control coordinates. The set $\mathcal V$ contains the sample--step pairs $(n,h)$ with an expert target. At each valid step, we average the absolute difference between predicted and expert commands over $\mathcal C_n$. We then average these per-step errors over all sample--step pairs in $\mathcal V$,
\begin{equation}
\mathcal L_{\rm IL}
=\underset{(n,h)\in\mathcal V}{\operatorname{mean}}\!
\left[\underset{c\in\mathcal C_n}{\operatorname{mean}}
\left|\hat A^{(n)}_{h,c}-A^{\star(n)}_{h,c}\right|\right].
\label{eq:imitation-loss}
\end{equation}

\ifdefined\HanTokenArXiv\else
\begin{figure*}[t]
\providecommand{\tabrow}{\rule[-2.5pt]{0pt}{8.4pt}}
\begingroup
  \centering
  \tabletitle{\textbf{Closed-loop success (\%)} by task on DexJoCo, by setting on Bench2Dex, and by task group on DexJoCo-X. \ifdefined\HanTokenArXiv We retrained ACT and GR00T N1.5 on both DexJoCo benchmarks and GR00T N1.7 on DexJoCo-X.\else We retrained ACT on DexJoCo and DexJoCo-X and GR00T N1.7 on DexJoCo-X. Other baselines are as reported.\fi{} \textbf{Best} and \underline{second best} per column.}
  \label{tab:main}
  \scriptsize
  \renewcommand{\arraystretch}{0.5}%
  \begin{minipage}[t]{0.41\textwidth}\vspace{0pt}
    \setlength{\tabcolsep}{1.2pt}
    \begin{tabular*}{\linewidth}{@{\extracolsep{\fill}}>{\tabrow}lcccccc@{}}
      \toprule
      & \multicolumn{6}{c}{\textbf{\dexjoco}~\citep{wang2026dexjoco}} \\
      \cmidrule(l){2-7}
      Method & iPad & Hanoi & Assem. & Micro. & Photo & \textbf{Avg.} \\
      \midrule
      ACT~\citep{zhao2023act}       & 17.3 & 4.7  & 0.0 & 72.0 & 19.3 & 22.7 \\
      DP-C~\citep{chi2023diffusion}           & \underline{52.0} & 12.7 & 3.3 & 54.0 & 24.0 & 29.2 \\
      DECO~\citep{li2026deco}                 & 40.0 & 18.0 & 0.0 & 64.0 & \underline{76.0} & 39.6 \\
      GR00T N1.5~\citep{nvidia2025gr00t}      & 12.7 & 0.7  & 0.7 & 50.7 & 40.7 & 21.1 \\
      $\pi_{0.5}$~\citep{black2025pi05}       & 34.0 & 39.3 & \underline{6.0} & \underline{77.3} & 74.0 & 46.1 \\
      Coordi-$\pi$~\citep{meng2026coordipi}   & \underline{52.0} & \underline{48.7} & \textbf{7.3} & 76.7 & 72.0 & \underline{51.3} \\
      \midrule
      \textbf{\method}                        & \textbf{55.3} & \textbf{62.0} & 4.0 & \textbf{81.3} & \textbf{76.7} & \textbf{55.9} \\
      \bottomrule
    \end{tabular*}
  \end{minipage}\hfill
  \begin{minipage}[t]{0.33\textwidth}\vspace{0pt}
    \setlength{\tabcolsep}{1.2pt}
    \begin{tabular*}{\linewidth}{@{\extracolsep{\fill}}>{\tabrow}lccccc@{}}
      \toprule
      & \multicolumn{5}{c}{\textbf{\benchdex}~\citep{yang2026bench2dex}} \\
      \cmidrule(l){2-6}
      Method & None & Equivariant & Invariant & Full & \textbf{Avg.} \\
      \midrule
      ACT~\citep{zhao2023act}            & 35.4 & 14.2 & 16.4 & 14.4 & 20.1 \\
      DP~\citep{chi2023diffusion}        & 7.4  & 2.2  & 2.4  & 2.4  & 3.6 \\
      GR00T N1.5~\citep{nvidia2025gr00t} & 36.6 & 14.0 & 24.8 & 18.4 & 23.5 \\
      GR00T N1.7                         & 40.2 & 12.2 & 28.8 & 30.0 & 27.8 \\
      $\pi_{0.5}$~\citep{black2025pi05}  & 30.4 & 17.8 & 25.2 & 24.2 & 24.4 \\
      Mora V0                            & \underline{41.8} & \textbf{31.8} & \underline{32.4} & \textbf{36.0} & \underline{35.5} \\
      \midrule
      \textbf{\method}                   & \textbf{65.2} & \underline{19.6} & \textbf{35.4} & \underline{35.9} & \textbf{39.0} \\
      \bottomrule
    \end{tabular*}
  \end{minipage}\hfill
  \begin{minipage}[t]{0.226\textwidth}\vspace{0pt}
    \setlength{\tabcolsep}{1.2pt}
    \begin{tabular*}{\linewidth}{@{\extracolsep{\fill}}>{\tabrow}lccc@{}}
      \toprule
      & \multicolumn{3}{c}{\textbf{\dexjocox}~\citep{jiang2026dexjocox}} \\
      \cmidrule(l){2-4}
      Method & 2-hand & 1-hand & \textbf{Avg.} \\
      \midrule
      ACT~\citep{zhao2023act} & 13.2 & 21.5 & 17.3 \\
      GR00T N1.7 & 39.6 & 51.7 & 45.7 \\
      $\pi_{0.5}$+Ego-Pi & 23.2 & 31.5 & 27.4 \\
      Being-H0.5$_\text{latent}$ & 25.6 & 40.7 & 33.1 \\
      Being-H0.5$_\text{native}$ & 36.7 & \underline{57.2} & 47.0 \\
      Being-H0.5$_\text{FAAS}$   & \underline{41.0} & 54.3 & \underline{47.7} \\
      \midrule
      \textbf{\method}   & \textbf{52.3} & \textbf{66.9} & \textbf{59.6} \\
      \bottomrule
    \end{tabular*}
  \end{minipage}
  \par\vspace{1.2mm}%
  \includegraphics[width=\textwidth]{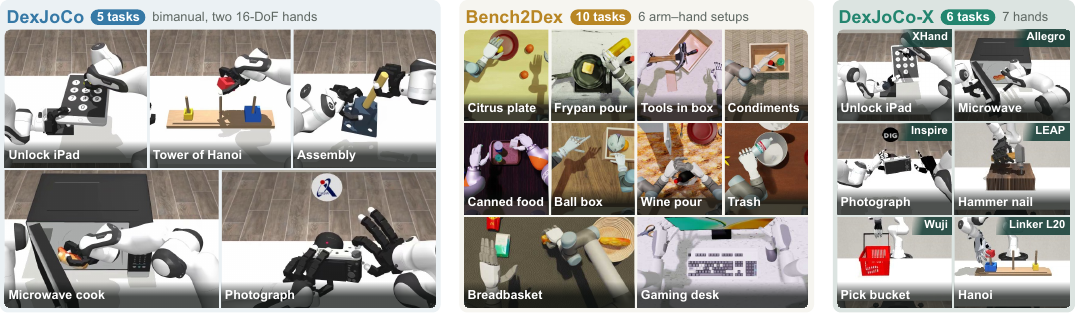}
  \captionof{figure}{{\ifdefined\HanTokenArXiv\bfseries\fi Simulation tasks and hand designs.} We use 100 demonstrations per \dexjoco task and report the better of two training seeds. On \benchdex we use 50 per task and estimated depth. On \dexjocox one policy trains on all 42 task--hand pairs.}
  \label{fig:sim-tasks}
\par\endgroup

\end{figure*}
\fi

For a block that extends beyond the demonstration, only its recorded steps contribute to the loss. Padding a hand with fewer actuators leaves the weight of each valid step unchanged.

At execution, one forward pass predicts all time blocks from the current observation. \ifdefined\HanTokenArXiv
For a normalized output $u$ in Figure~\ref{fig:overview}(c), Equation~\eqref{eq:hand-coordinates} gives the controller target $d_j(\sigma_j u+\mu_j)$. We apply this conversion to each of the four outputs and return them to the actuator slot for joint $j$. For example, the third output of the second four-step block supplies the seventh position command for that joint. The heatmap displays the difference from the measured angle for visualization. The controller receives an absolute position at each step.
\else
We undo the hand normalization and restore the robot's actuator order and axis directions.
\fi Each row of $\hat A$ then supplies the controller with synchronized arm and hand targets for one step. When the policy replans, its queries start from the newly measured state.

\clearpage
\begingroup
\setlength{\dbltextfloatsep}{1.35\baselineskip}
\twocolumn[{\vspace{.79\baselineskip}}]

\raggedbottom
\setlength{\textfloatsep}{6pt plus 1fil minus 1pt}
\setlength{\parskip}{0pt}
\makeatletter
\renewcommand{\section}{\@startsection{section}{1}{\z@}{\baselineskip}{1sp}%
  {\normalfont\normalsize\centering\scshape}}
\renewcommand{\subsection}{\@startsection{subsection}{2}{\z@}{\baselineskip}{1sp}%
  {\normalfont\normalsize\itshape}}
\makeatother
\clubpenalty=10000
\widowpenalty=10000
\section{Experiments}
\label{sec:experiments}

\noindent\textbf{RQ1. Policy performance.} How does \method compare with pretrained policies in per-task and seven-hand training?\par
\noindent\textbf{RQ2. Action supervision.} With the training data fixed, how does closed-loop success depend on the prediction unit, shared hand mappings, and the encoding of joint correspondence?\par
\noindent\textbf{RQ3. Bimanual coordination.} With few demonstrations, can a task-specific policy coordinate two hands that play different roles during a real-robot task?

\subsection{Closed-Loop Control in Simulation}
\label{sec:main-results}

Table~\ref{tab:main} reports closed-loop task success on the benchmarks in Figure~\ref{fig:sim-tasks}. On \dexjoco and \benchdex, we keep the visual encoder frozen and train a separate action decoder from scratch for each task. Of the 202M parameters in the \dexjoco policy, 117M belong to the action decoder. We train it for 80,000 updates with a batch size of 32. Its inputs are frozen DINOv3 ViT-B/16 features from three cameras and the current robot state. Each hand query predicts four consecutive joint positions within a 32-step action chunk. On \dexjocox, one policy controls seven hand designs across six tasks. We retrained ACT and GR00T~N1.5 on both \dexjoco and \dexjocox, obtaining success rates close to the published values. We also retrained GR00T~N1.7 on \dexjocox. For the remaining baselines, we report published results.

\textbf{Five tasks on one hand design.}
On \dexjoco, all five tasks use the same pair of 16-DoF hands and 100 demonstrations per task. Taking the better of two training seeds per task, \method achieves 55.9\% mean success. Hanoi and Unlock iPad account for most of its advantage over $\pi_{0.5}$ in Table~\ref{tab:main}. Hanoi illustrates why the prediction unit might matter. The robot must make two successive disk moves~\citep{wang2026dexjoco}. Closing the fingers around each disk supplies supervision to the same joint readout, even when the grasp occurs in a different time block. Each query still attends to the scene and both hands, allowing it to predict different targets for the two grasps. With the Hanoi demonstrations held fixed, predicting short joint trajectories improves success over per-step action vectors, and sharing the hand mappings improves it further, as shown in Table~\ref{tab:ladder}.

On Unlock iPad, the policy must hold the tablet while entering a sequence of digits. Although \method outperforms $\pi_{0.5}$ on this task, dividing the same 32-step horizon into four-step blocks helps Hanoi but not Unlock iPad at the full demonstration budget. Section~\ref{sec:ablation} examines how the choice of block length affects control. Assembly illustrates a limit of reusing grasp motions. The left hand holds a tray while the right inserts a peg into its hole. Even with two stable grasps, the wrist commands must bring the peg and hole into alignment. The endpoint requires both a stable grasp and a successful insertion. Even the strongest policy in Table~\ref{tab:main} completes fewer than one in ten trials.

\textbf{Changes in task geometry and visual context.}
On \benchdex, we use 50 demonstrations per task and estimated depth across ten tasks and six arm--hand setups. Figure~\ref{fig:bench-conditions} illustrates the four test conditions. None replays a reference scene. Equi.\ resamples object poses and table height while retaining the reference visual context. Inv.\ keeps the reference task geometry and varies the background, tabletop texture, lighting, camera pose, and distractors. Full samples both groups independently of the reference scene~\citep{yang2026bench2dex}. In the Condiments example, the Equi.\ tabletop is 4.5\,cm higher than in None, so the hand must change its approach height to grasp the same bottle. Across the 26 benchmark tasks, $\pi_{0.5}$ and GR00T~N1.5 score lower under Equi.\ than Inv., while ACT and Diffusion Policy show the reverse ordering.

\begin{figure}[t]
  \centering
  \includegraphics[width=\columnwidth]{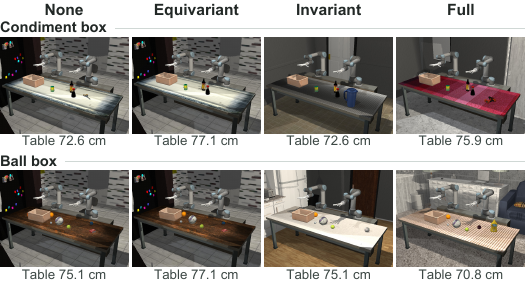}\par\nointerlineskip
  \caption{\textbf{Bench2Dex test conditions.} 3D reset reconstructions use a fixed view and lighting, with both arms in their home pose.}
  \label{fig:bench-conditions}
\end{figure}

\method leads on the reference scenes, where its success exceeds Mora~V0 by 23.4 percentage points. Under geometric changes Mora~V0 leads, and the two policies perform similarly under Full. In the Condiments demonstrations, one hand places two bottles into a box. Finger motions from both placements train the same four-step readout, while the arm commands can change with the pose of each bottle. With the demonstrations and evaluation episodes fixed, changing from per-step action vectors to four-step joint trajectories improves stage completion under Equi.\ from 28.0\% to 45.3\% on this task, as shown in Table~\ref{tab:ladder}. Short joint trajectories thus help the policy complete more stages under a change in geometry. To finish the task, it must still bring each bottle to the box and release it upright.

\textbf{One policy for seven hand designs.}
On \dexjocox~\citep{jiang2026dexjocox}, one policy trains on all seven hands and six tasks. Consider the index knuckle on two hands whose controllers list their actuators in different orders. In \method, demonstrations from both hands train the same four-step readout. Each query identifies the finger and its position along the kinematic chain, and the decoder also receives the hand design and current joint state. Corresponding joints can therefore share supervision while receiving different commands. Across the 42 training task--hand pairs, the policy achieves 59.6\% mean success, 11.9 points above the strongest baseline in Table~\ref{tab:main}.

\begin{table}[t]
  \centering
  \tabletitle{\rightskip=0pt\parfillskip=0pt
    \textbf{One HanToken policy for seven DexJoCo-X hands.}\linebreak
    Each cell reports successful trials out of 150 for one hand and task.}
  \label{tab:hand-task-success}
  \footnotesize
  \setlength{\tabcolsep}{2.8pt}
  \renewcommand{\arraystretch}{1.06}
  \begin{tabular*}{\columnwidth}{@{\extracolsep{\fill}}lrrrrrr@{}}
    \toprule
    & \multicolumn{3}{c}{\textbf{Bimanual}} & \multicolumn{3}{c}{\textbf{Single-hand}}\\
    \cmidrule(lr){2-4}\cmidrule(l){5-7}
    Hand design & Micro. & iPad & Photo & Nail & Bucket & Hanoi\\
    \midrule
    Wuji & 150 & 0 & 25 & 107 & 143 & 3\\
    Allegro & 24 & 12 & 34 & 95 & 138 & 67\\
    Inspire & 56 & 28 & 78 & 96 & 148 & 32\\
    LEAP & 44 & 36 & 132 & 96 & 140 & 92\\
    XHand & 135 & 132 & 106 & 130 & 141 & 24\\
    Linker L20 & 144 & 129 & 92 & 122 & 120 & 32\\
    Sharpa Wave & 108 & 62 & 120 & 122 & 149 & 110\\
    \bottomrule
  \end{tabular*}
\end{table}

Table~\ref{tab:hand-task-success} shows where this shared policy still depends on the combination of hand and task. With Wuji it completes every Microwave trial, while with LEAP it completes fewer than a third. The order reverses on Photograph, where LEAP completes 132 trials and Wuji only 25. Both tasks require two hands, but the contacts differ. Loading the microwave requires opening the door and placing food inside. Taking a photograph requires one hand to keep the camera aimed while the other reaches the shutter. Across all 42 evaluations, the policy predicts short joint trajectories with shared hand mappings and explicit joint correspondence. With demonstrations fixed, which choices improve closed-loop success?

\subsection{Action Representation and Cross-Hand Sharing}
\label{sec:ablation}

Table~\ref{tab:ladder} holds the demonstrations, visual features, joint alignment, horizon, and training schedule fixed. We first change which commands a query predicts, then which hand targets train the same mappings. We then examine which joint motions recur in the demonstrations, how many steps a query should predict, and how joint identities carry across designs.

\vspace{.23\baselineskip}
\par\smallskip\noindent\begin{minipage}{\columnwidth}
  \centering
  \tabletitle{\textbf{Fixed-data ablations of HanToken.} Results are task success on DexJoCo and stage completion on Bench2Dex (\%).}
  \label{tab:ladder}
  \scriptsize
  \setlength{\tabcolsep}{.8pt}
  \renewcommand{\arraystretch}{1.06}
  \begin{tabular*}{\columnwidth}{@{\extracolsep{\fill}}l@{\hskip 3pt}ccc@{\hskip 4pt}ccccc@{\hskip 4pt}cc@{\hskip 3pt}cc@{}}
    \toprule
    & \multicolumn{3}{c@{\hskip 4pt}}{\multirow{2}{*}{Components}}
    & \multicolumn{5}{c@{\hskip 4pt}}{\textcolor[HTML]{234F6B}{\multirow{2}{*}{\textbf{DexJoCo}}}}
    & \multicolumn{4}{c}{\textcolor[HTML]{795012}{\textbf{Bench2Dex}}} \\
    & \multicolumn{3}{c@{\hskip 4pt}}{} & \multicolumn{5}{c@{\hskip 4pt}}{}
    & \multicolumn{2}{c@{\hskip 3pt}}{Condiments} & \multicolumn{2}{c}{Ball box} \\
    \cmidrule(r{3pt}){2-4}\cmidrule(r{3pt}){5-9}\cmidrule(r{3pt}){10-11}\cmidrule{12-13}
    Policy & Joint & Share & Code & iPad & Hanoi & Micro. & Photo & Mean & None & Equi & None & Equi \\
    \midrule
    Per step           & & & & 41.3 & 38.0 & 64.0 & 52.7 & 49.0
                       & 96.0 & 28.0 & 44.3 & 14.2 \\
    Per joint          & $\checkmark$ & & & 51.3 & 50.0 & 74.0 & 62.0 & 59.3
                       & \underline{97.3} & \underline{45.3} & 36.9 & 28.3 \\
    + Pos. code        & $\checkmark$ & & $\checkmark$ & 54.7 & 46.0 & 70.0 & 60.7 & 57.8
                       & \textbf{100.0} & 30.7 & \textbf{58.5} & \underline{31.7} \\
    + Sharing          & $\checkmark$ & $\checkmark$ & & \textbf{62.7} & \underline{61.3} & \textbf{82.7} & \underline{66.7} & \underline{68.3}
                       & --- & --- & --- & --- \\
    \midrule
    \rowcolor[HTML]{EFF2F4}
    \textbf{Full}      & $\checkmark$ & $\checkmark$ & $\checkmark$ & \underline{55.3} & \textbf{62.0} & \underline{81.3} & \textbf{76.7} & \textbf{68.8}
                       & 96.0 & \textbf{46.7} & \underline{51.7} & \textbf{37.5} \\
    \bottomrule
  \end{tabular*}
\end{minipage}\par\smallskip

\vspace{.39\baselineskip}

\textbf{Action representation and cross-hand sharing.}
In the per-step policy, a query predicts an action vector for one future step. In the per-joint policy, a hand query predicts a sequence of four commands for one joint. This change improves success on all four \dexjoco tasks, from a mean of 49.0\% to 59.3\%. The improvement ranges from 9.3 percentage points on Photograph to 12.0 on Hanoi. These two rows use separate hand mappings, so changing the prediction unit already helps before any weights are tied across hands.

We next tie the joint embedding, hand state projection, and readout across sides, retaining the same short trajectories. The mean increases from 59.3\% to 68.3\%, again with a gain on each task. This comparison measures the combined effect of sharing the three mappings. The readout can receive gradients from both sides while producing a different command for each hand because each query retains its own feature.

On \benchdex, Table~\ref{tab:ladder} measures stage completion. Reaching a later stage can raise this score even when the policy fails at the final placement. For instance, 37.5\% on Ball box under geometric variation measures progress within one task. The success rates in Table~\ref{tab:main} require completing the entire task and are averaged across ten task-specific policies. Short joint trajectories improve progress on both tasks under geometric changes. On the reference scenes they help Condiments slightly but reduce progress on Ball box. At fixed hand-position encoding, sharing helps both tasks under geometric changes. In the reference scenes, however, the same change reduces stage completion for both Condiments and Ball box.
\par

\twocolumn[{\begin{minipage}{\textwidth}
  \centering
  \includegraphics[width=\linewidth]{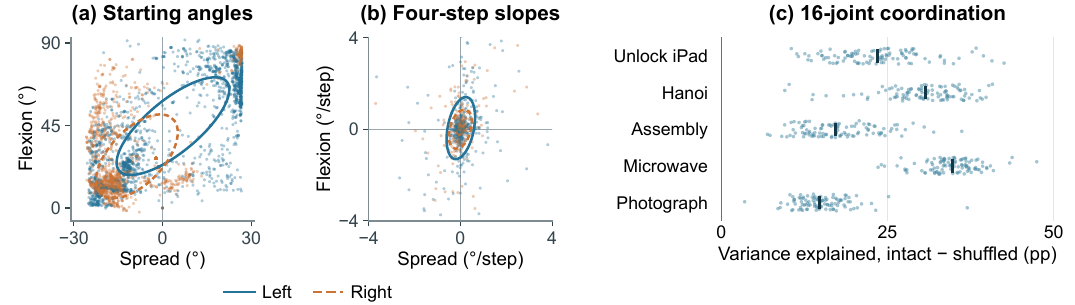}\par\nointerlineskip
  \captionof{figure}{\textbf{Joint coordination across hands.} (a,b) Left and right index-joint commands in four-step windows after mirror alignment. Ellipses mark one standard deviation. (c) Each dot compares intact and shuffled coordination in one held-out left-hand demonstration. Bars mark task medians.}
  \label{fig:mirror-motion}
\end{minipage}\vspace{.225\baselineskip}}]

\textbf{Do the two hands coordinate their joints in similar ways?}
The index knuckles in Figure~\ref{fig:mirror-motion}(a) start at different angles on the two hands. Their rates of motion overlap in panel~(b), especially near zero. Two stationary fingers can produce that overlap. To find evidence of coordination, we ask whether knowing which joints move together on the right helps describe how joints move together on the left.

Consider a left-hand grasp in which the index and middle fingers curl together. We keep each finger's four-step motion but pair it with a window drawn independently from the other finger. The index finger can now be curling while the middle finger is still. We apply this shuffle across all 16 joints. It preserves the motion of each joint in isolation and removes the timing that linked their motions in the original grasp.

Panel~(c) measures what that timing contributes. We use principal component analysis to extract five patterns of joint motion from right-hand demonstrations. On a held-out demonstration, we mirror-align the left hand and measure how much of its motion those patterns explain, using displacements from each joint's starting angle. Each dot shows the variance explained with timing intact minus the expected value after independent shuffling. A dot at zero would mean that the right-hand patterns describe the original and shuffled motions equally well. Every dot falls to the right of zero, so preserving the timing between joints helps explain the left-hand motions in every demonstration. Across demonstrations, the explained fraction falls from 57.4\% to 33.3\%. Keeping the timing and permuting the non-thumb finger identities retains much of the explained variance. The two hands thus share some ways of moving joints together even when different fingers participate.

\textbf{Why predict four steps per joint query?}
Both policies in Figure~\ref{fig:token-span} predict the next 32 steps in one pass. Consider the target for one joint at steps 1 and 5. With a single query for its whole trajectory, the two targets train different outputs. With four-step blocks, both targets are the first output of a block and train the same weights. The queries for those blocks have different time indices and can produce different angles. A motion seen early in one demonstration can therefore train the same readout when it occurs later in another. Blocking gives the joint a distinct feature for each interval. The readout learns from the same offset in every interval, while each block's feature determines the angle that the readout predicts.

\newpage
\noindent\begin{minipage}{\columnwidth}
  \centering
  \includegraphics[width=\columnwidth]{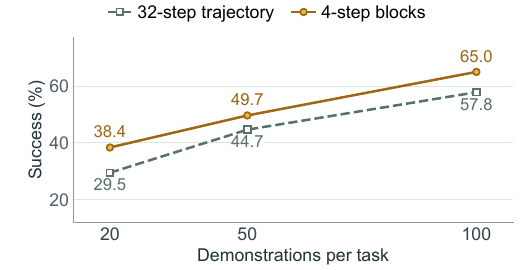}\par\nointerlineskip
  \captionof{figure}{\textbf{Block length and demonstration budget.} Curves show mean success on four \dexjoco tasks. Both policies predict 32 steps.}
  \label{fig:token-span}
\end{minipage}\par\vspace{.76\baselineskip}

Four-step blocks give higher mean success at every demonstration budget. With 20 demonstrations per task, all four tasks improve. With 100, the shorter blocks help Hanoi, but the full trajectory works better on Unlock iPad. Thus the advantage holds across tasks at the smallest budget and varies by task when more demonstrations are available.

\vspace{.16\baselineskip}
\par\smallskip\noindent\begin{minipage}{\columnwidth}
  \centering
  \tabletitle{\textbf{Cross-design training on DexJoCo-X.} Task success (\%) on Wuji (top) and on the three training hands (bottom).}
  \label{tab:cross-design}
  \footnotesize
  \setlength{\tabcolsep}{2pt}
  \begin{tabular*}{\columnwidth}{@{\extracolsep{\fill}}lrrrr@{}}
    \toprule
    Training hands & Microwave & iPad & Photo & Mean \\
    \midrule
    Wuji only       & \underline{96.7} & \underline{0.7} & \underline{26.0} & \underline{41.1} \\
    All three       & \textbf{100.0} & \textbf{14.0} & \textbf{28.0} & \textbf{47.3} \\
    \midrule
    Joint encoding      & Wuji & Allegro & Inspire & Mean \\
    \midrule
    Channel index       & \underline{40.4} & \underline{7.8} & \underline{40.0} & \underline{29.4} \\
    Hand-position encoding & \textbf{48.2} & \textbf{22.0} & \textbf{44.2} & \textbf{38.1} \\
    \bottomrule
  \end{tabular*}
\end{minipage}\par\smallskip

\textbf{What transfers across hand designs?}
The upper half of Table~\ref{tab:cross-design} always tests the Wuji hand. Adding Allegro and Inspire demonstrations to the Wuji training set helps most on Unlock iPad. At the relaxed tolerance, training on three hands succeeds in every trial completed by the Wuji-only policy and in 20 trials where that policy fails.

The lower half keeps the demonstrations from all three hands fixed and changes how a query identifies its joint. A channel number picks out one actuator on a given hand, but that number can refer to another finger on a different hand. Encoding the finger and its position along the chain improves success on every hand, most on Allegro. With seven hands, each shared task--hand pair is sampled about a third as often. Mean success on the same pairs is higher when the policy trains only on the three hands.

\par

\twocolumn[{\begin{minipage}{\textwidth}
  \centering
  \includegraphics[width=\textwidth]{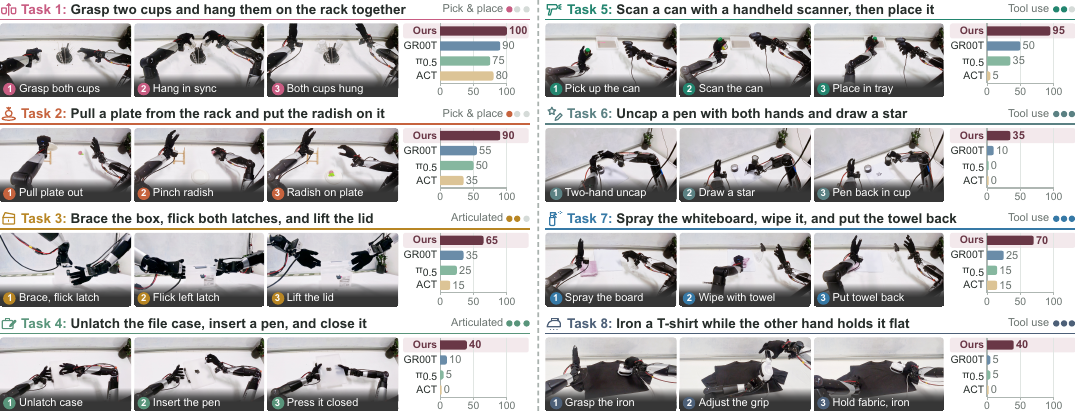}\par\nointerlineskip
  \captionof{figure}{\textbf{Real-robot task sequences and closed-loop success.} Frames show three stages of each task, grouped by task type. Dots indicate difficulty. Bars show success rates over 20 consecutive trials per policy and task. Ours denotes \method and GR00T denotes GR00T~N1.7.}
  \label{fig:real}
\end{minipage}\vspace{.899\baselineskip}}]

\subsection{Bimanual Coordination on a Real Robot}
\label{sec:real}

Figure~\ref{fig:hardware-setup} shows the platform used for teleoperation and policy evaluation. Each seven-joint Nero arm carries a WujiHand~2 with 20 actuated joints. An overhead D435 observes both hands and the objects on the table. A D405 moves with each wrist and provides a closer view as the fingers approach an object. The operator uses Wuji gloves and VIVE trackers during demonstration collection. At deployment the policy uses the three views and the measured robot state to predict 32 synchronized steps for all 54 joints. Each step contains an absolute target angle for every arm and finger joint, so the two hands can receive different commands at the same instant.

\par\vspace{.59\baselineskip}\noindent\begin{minipage}{\columnwidth}
  \centering
  \includegraphics[width=\linewidth]{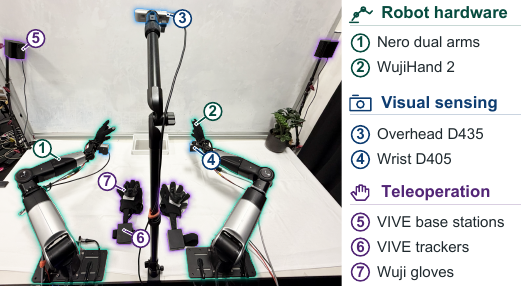}\par\nointerlineskip
  \captionof{figure}{\textbf{Real-robot setup.} The key identifies the arm--hand hardware, cameras for policy observations, and teleoperation equipment.}
  \label{fig:hardware-setup}
\end{minipage}\par\vspace{.60\baselineskip}

\textbf{Evaluation.}
For each task in Figure~\ref{fig:real}, we train a separate policy on 10--25 teleoperated demonstrations. \method and ACT~\citep{zhao2023act} use the same demonstrations and frozen DINOv3 features~\citep{simeoni2025dinov3}. Each method attempts each task in 20 consecutive trials. To complete a trial, the policy must perform the final action as well, for example returning the towel after wiping the board or pressing the file case closed.

Across the eight tasks, \method completes 107 of 160 trials, compared with 56 for GR00T~N1.7, the strongest baseline overall. \method leads on all eight tasks, spanning pick-and-place, articulated objects, and tool use.

\newpage
\textbf{When one hand sets the goal for the other.}
The two pick-and-place tasks show how the relation between the hands can change even with familiar objects. In the cup task, each hand carries one cup to the rack, and all four policies succeed at least 15 times. In the radish task, one hand first pulls out a plate. Where it puts the plate determines where the other hand must release the radish. \method completes 18 trials, close to its 20 on the cups. GR00T goes from 18 completions on the cups to 11 on the radish.

\textbf{Simultaneous alignment and sequential tool use.}
Scanning and wiping each use 15 demonstrations and give the largest gains over the strongest baseline, nine additional completions out of 20. The demands differ. To scan a can, one hand must present the can while the other aims the scanner, then the can must be placed in the tray. Wiping requires first spraying the board, setting the bottle down, and then using the towel and returning it. \method completes 19 scans and 14 wipes. For a scan, where one hand holds the can determines how the other must orient the scanner. During wiping, the hand that sprayed the board has already put its tool aside when the other hand picks up the towel. Although the hands use their tools in succession, the area sprayed by the first hand determines where the second hand must wipe.

\textbf{Changing roles within a trial.}
When opening the box, one hand braces the lid as the other releases the first latch. The bracing hand then operates the second latch before the lid can be lifted. Each joint query retains its hand identity and attends to the other hand's queries, so a common readout can issue a steady target to one hand and a changing target to the other. \method completes the whole sequence in 13 of 20 trials. Moving both hands away at the first latch would leave the lid unsupported. Holding the bracing hand still at the second would leave it latched. What the bracing hand must do next depends on the state of the first latch. The same fingers that stabilize the lid must move to the second latch and then participate in lifting the lid. The policy completes this change of roles with the same readout throughout.

\clearpage
\noindent\begin{minipage}{\columnwidth}
  \centering
  \includegraphics[width=\linewidth]{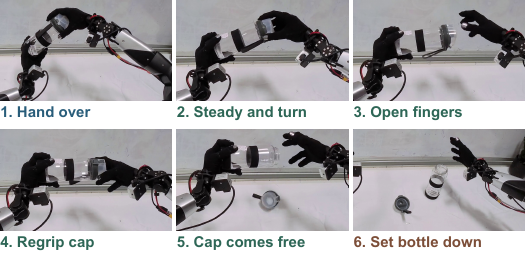}\par\nointerlineskip
  \captionof{figure}{\textbf{Opening a water bottle.} In this additional recording the fingers regrip the cap between turns. The cap comes free in frame 5.}
  \label{fig:bottle-opening}
\end{minipage}\par\vspace{.71\baselineskip}

\textbf{Recognizing when the cap comes free.}
Figure~\ref{fig:bottle-opening} illustrates a difficulty we observed in bottle-opening rollouts. While the cap is still threaded onto the bottle, the right hand can briefly open its fingers to take a fresh grip. The left hand steadies the bottle and the threads keep the cap in place. Once the last thread disengages, opening the fingers can let the cap fall. The fingers must now keep hold of the cap, although the final turn changes its appearance only slightly.

In our rollouts, the policy could loosen the cap yet fail to keep it between the fingertips as it came free. In frame~5 the cap has already cleared the neck and is outside the grasp. By then the opportunity to secure it has passed. The difficult visual judgment is whether the threads have disengaged while the cap is still within reach. This additional recording documents the failure mode qualitatively. The eight tasks evaluated in repeated trials supply the success rates in Figure~\ref{fig:real}.

\textbf{What the hardware score measures.}
Drawing a star, ironing a shirt, and closing the file case remain difficult. \method completes fewer than half of its attempts on each. Consider the file case. Unlatching it and placing the pen inside still leave the final closing action to perform. A trial with the lid open counts as a failure even if the preceding actions succeeded. Likewise, uncapping a pen still leaves the drawing and return, while ironing requires the fabric to stay flat throughout the stroke. The support hand on the ironing task has a different responsibility from the hand that closes the case. Its contact with the shirt must persist as the iron moves. A successful ironing trial requires this sustained contact through the stroke. On the file case, success is determined at the end, when both hands have pressed the lid shut with the pen inside.

\textbf{Measuring the time to update a grasp.}
An action chunk gives the controller commands to execute while it waits for another prediction. In the timed bottle run, it used 110 distinct predictions over roughly one minute. Each prediction supplied several successive joint commands. To measure the cost of responding to a fresh observation, we count a chunk once, at its first use. Otherwise a prediction that stayed active longer would contribute more heavily to the latency distribution.

We applied the same rule to cup-rack runs of ACT with frozen DINOv3 features, $\pi_{0.5}$ using OpenPI, and GR00T~N1.7. All ran on the same robot computer. For OpenPI we pooled the chunks used in two runs before the joint-limit guard stopped execution. The timed samples include the first chunk used for motion and end at the final command actually executed.

\newpage
\noindent\begin{minipage}{\columnwidth}
  \centering
  \includegraphics[width=.94\linewidth]{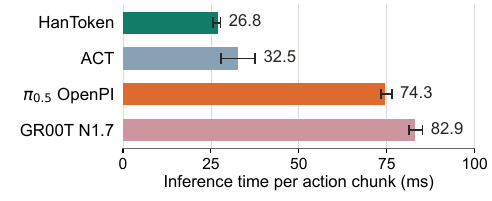}\par\nointerlineskip
  \captionof{figure}{\textbf{Inference on the robot's RTX~5090.} Bars show median latency per action chunk. Whiskers span the 25th to 75th percentiles.}
  \label{fig:real-timing}
\end{minipage}\par\smallskip\vspace{.508\baselineskip}

\textbf{Inference during closed-loop execution.}
Figure~\ref{fig:real-timing} measures the interval from processing the camera inputs and joint state to returning a complete trajectory on the CPU. The bars summarize the chunks actually used for control, including the first prediction used for motion. Camera acquisition, communication outside the policy backend, pre-execution warm-up, and physical motion fall outside this interval.

On the bottle task, \method returned a 32-step chunk in a median of 26.8\,ms. ACT was the closest in median latency, although the middle half of its calls covered a wider interval. OpenPI and GR00T took longer per call in their cup-rack deployments. ACT and OpenPI returned 50 steps per call, while GR00T returned 40. During the bottle deployment the controller sent joint targets at 30\,Hz. The controller was configured to request another observation-based prediction after 16 control steps, halfway through the 32-step horizon. Between policy calls it advanced through the trajectory already in use. When a new prediction arrived, the controller combined the overlapping chunks to update the joint targets. The new chunk updates the commands for the remainder of the turn using the latest images and joint angles.

\section{Conclusion and Limitations}
\label{sec:planned-experiments}
\textbf{Conclusion.}
\method predicts short trajectories for individual hand joints while coordinating both arms and hands in a single decoder. Targets from different fingers, hands, and time blocks can therefore train the same readout even when the two hands need different commands. With the demonstrations held fixed, short trajectories and shared hand mappings each improve closed-loop success on four \dexjoco tasks. Across hand designs, identifying a joint by finger and kinematic depth improves control over a channel index. On hardware, the policy completes sequences that require simultaneous alignment, a transfer of support, or a change of hand roles.

\textbf{Limitations.}
Bottle opening exposes a limit of vision-based control when the final release of the threads looks much like another turn. A useful hardware test would compare vision alone with vision and contact feedback on the same bottle, scoring both release of the threads and retention of the detached cap. The hardware study also leaves open how much one hand learns from supervision on the other. In simulation, the short-block comparison changes both the number of queries and the sharing of output weights, and the cross-design tests cover hands seen in training. Tests on a new hand would establish whether the learned correspondence transfers to an unfamiliar actuator layout.

\par\endgroup
\clearpage
\bibliographystyle{plainnat}
\begingroup
\renewcommand*{\href}[2]{#2}
\bibliography{refs}
\endgroup

\end{document}